\documentclass[11pt,a4paper]{article}

\usepackage[margin=1in]{geometry}
\usepackage{amsmath,amssymb,amsthm}
\usepackage{booktabs}
\usepackage{graphicx}
\usepackage{xcolor}
\usepackage{hyperref}
\usepackage{enumitem}
\usepackage{microtype}
\usepackage{tikz}
\usetikzlibrary{arrows.meta,positioning,shapes.geometric,fit,backgrounds}

\definecolor{accent}{HTML}{1B4965}
\definecolor{muted}{HTML}{5C677D}
\definecolor{softbg}{HTML}{F5F7FA}
\definecolor{boxborder}{HTML}{CBD5E1}

\hypersetup{
    colorlinks=true,
    linkcolor=accent,
    citecolor=accent,
    urlcolor=accent
}

\newcommand{\doop}{\operatorname{do}}

\makeatletter
\long\def\@makecaption#1#2{%
  \vskip\abovecaptionskip
  \sbox\@tempboxa{\small\textbf{#1:} #2}%
  \ifdim \wd\@tempboxa >\hsize
    {\small\textbf{#1:} #2\par}
  \else
    \global \@minipagefalse
    \hb@xt@\hsize{\hfil\box\@tempboxa\hfil}%
  \fi
  \vskip\belowcaptionskip}
\makeatother

\title{\textbf{ULoC: A Sparse Foundation Model for the\\Unified Ladder of Causation}}
\author{Max Pagels\\{\small Independent Researcher}\\{\small \texttt{max.pagels@protonmail.com}}}
\date{\today}

\begin{document}
\maketitle

\begin{abstract}
Practitioners are typically interested in answering three types of questions from tabular data: what will happen given what we have observed (\emph{association}), what will happen if we intervene by changing the value of a variable (\emph{intervention}), and what would have happened to an individual had some different set of choices been taken (\emph{counterfactuals}).

We present \textbf{ULoC} (Unified Ladder of Causation), a prior-data fitted network trained on synthetic structural causal models and public datasets. ULoC supports causal graph discovery, observational prediction, interventions, fusion of observational and experimental data, and individual counterfactuals in a single pretrained network. The architecture combines sparse row attention with induced column attention to process wide and tall tables, an important real-world consideration.

Open-weight checkpoints and inference code are available at \url{https://huggingface.co/liminalplanes/uloc}.
\end{abstract}

\section{Introduction \& Motivation}
\label{sec:intro}

Modern machine learning operates mostly on \emph{associations}. Given a table of historical measurements, standard supervised learning estimates the conditional distribution $P(Y \mid X, T)$. When treatment assignment is not randomised, interpreting predictions in a causal sense requires additional assumptions, such as adjusting for confounding and sufficient overlap between treatment groups. Confounding variables may bias estimates and in extreme cases even flip the \emph{signs} of estimates, resulting in costly mistakes and incorrect decision-making.

Causal inference addresses this gap by formalising when causal questions can be answered from data, under what assumptions, and how to estimate causal effects reliably. As different causal questions require fundamentally different kinds of information and assumptions, Pearl~\cite{pearl2009causality,pearl2018book} organised causal reasoning into a hierarchy known as the \emph{Ladder of Causation}, with three constituent rungs:
\begin{enumerate}[leftmargin=1.8em, itemsep=2pt]
    \item \textbf{Rung 1 (Association / Seeing):} Predicting an unobserved feature from observed ones, $P(Y \mid X = x, T = t)$. Typically, supervised learning is concerned with this rung.
    \item \textbf{Rung 2 (Intervention / Doing):} Predicting the outcome when we ``force'' a variable to a given value, severing any natural causes ($P(Y \mid \doop(T = t))$).
    \item \textbf{Rung 3 (Counterfactuals / Imagining):} Predicting what would have happened to a \emph{specific} unit $i$ whose factual record $(x_i, t_i, y_i)$ we already observed, had we intervened to set $T = t'$ instead ($P(Y_i(t') \mid X_i = x_i, T_i = t_i, Y_i = y_i)$). Note that such counterfactuals are inherently questions asked after-the-fact.
\end{enumerate}

A practitioner who needs answers across this ladder typically assembles a pipeline. First, assumptions are noted, often by designing a \emph{Directed Acyclic Graph} (DAG) that makes causal relationships explicit. This is done either manually or aided by a causal graph discovery algorithm. Second, the practitioner determines whether the causal effect of interest is \emph{identifiable}, i.e., recoverable from the observed data distribution. For Rung~2 problems, a causal graph can help determine whether the available data and assumptions suffice for such identification. For estimation, an estimator must then be selected (e.g., Double Machine Learning~\cite{chernozhukov2018dml} or Causal Forests~\cite{wager2018causalforests}). Third, if observational data is to be combined with data from a randomised controlled trial (\emph{data fusion}), or if Rung~3 counterfactual estimates are required, additional modelling may be needed. Clearly, across these steps, errors can accumulate, resulting in estimates that may be biased and have unrealistically narrow uncertainty.

\emph{Prior-Data Fitted Networks} (PFNs) offer a different solution: practitioners are provided with pre-trained models to aid with different pipeline steps. Instead of manual fitting of models to datasets, models (typically neural networks) are pretrained once on large amounts of example data drawn from a prior over \emph{Structural Causal Models} (SCMs): systems in which each variable is a function of its (causal) parents and an unobserved random noise term. Training PFNs might rely solely on synthetic SCMs, or be augmented with SCMs distilled from real-world datasets. At test time, the PFN reads the dataset as input and outputs a predictive distribution, often in a single forward pass. This distribution can then be used to infer uncertainty, and provide point estimates.

PFNs have been developed for both associative tasks (e.g., TabPFN~\cite{hollmann2025tabpfn}) and causal tasks (e.g., CausalPFN~\cite{balazadeh2025causalpfn}, TabPFN-CFM~\cite{zhu2026tabpfncfm}), gaining adoption due to strong empirical performance on tabular data. However, in the causality space, PFNs rarely cover all of the following practical considerations:

\begin{enumerate}[leftmargin=1.8em, itemsep=2pt]
    \item \textbf{Coverage:} Many causal PFNs either focus solely on graph discovery, Rung~2 treatment effects, counterfactuals, or a subset combination, instead of the full rung.
    \item \textbf{Data type and mechanism support.} Many classical causal methods and causal PFNs are limited to linear or additive mechanisms, binary treatments, or small discrete variable sets. Real-world datasets are often mixed-type, heavy-tailed, and non-linear.
    \item \textbf{Estimand support.} Applications require flexibility in the causal quantities that can be estimated. Average treatment effects (ATE), conditional average treatment effects (CATE), average treatment effects on the treated (ATT), continuous dose--response curves, and data fusion are all of use in practice.
    \item \textbf{Scaling:} Dense transformers apply self-attention across all $d$ columns ($O(d^2)$) and all $n$ rows ($O(n^2)$), plus $O(d^2)$ dense graph heads. These costs can limit training and inference on wide or tall tables.
\end{enumerate}

\textbf{ULoC} combines all three rungs, data fusion and causal graph discovery in a single model for mixed data and non-linear causal mechanisms. Sparse row attention and induced column attention allow it to process wide and tall tables.

\section{The ULoC Architecture}
\label{sec:arch}

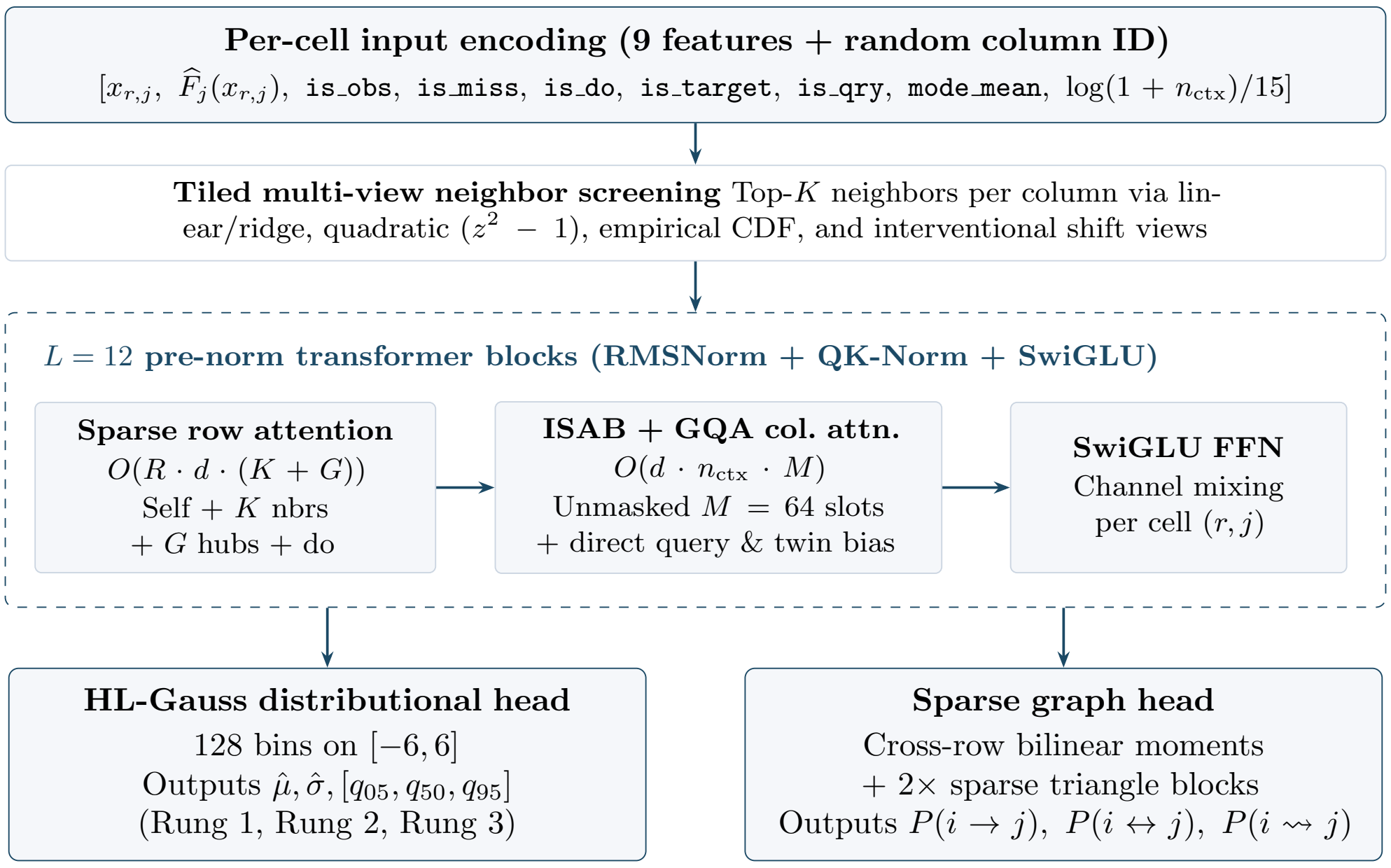
\begin{figure}[t]
\centering
\resizebox{0.82\textwidth}{!}{%
\begin{tikzpicture}[
    node distance=0.55cm and 0.7cm,
    box/.style={rectangle, draw=accent, rounded corners=3pt, fill=softbg, align=center, font=\small, inner sep=6pt},
    smallbox/.style={rectangle, draw=boxborder, rounded corners=2pt, fill=white, align=center, font=\footnotesize, inner sep=5pt},
    arrow/.style={-{Stealth[length=5pt]}, thick, draw=accent}
]
    \node[box, minimum width=15.0cm, text width=14.4cm] (input) {\textbf{Per-cell input encoding (9 features + random column ID)}\\[2pt]
    \footnotesize $[x_{r,j},\ \widehat{F}_j(x_{r,j}),\ \texttt{is\_obs},\ \texttt{is\_miss},\ \texttt{is\_do},\ \texttt{is\_target},\ \texttt{is\_qry},\ \texttt{mode\_mean},\ \log(1+n_{\text{ctx}})/15]$};

    \node[smallbox, below=0.45cm of input, minimum width=15.0cm, text width=14.4cm] (screen) {\textbf{Tiled multi-view neighbor screening} Top-$K$ neighbors per column via linear/ridge, quadratic ($z^2-1$), empirical CDF, and interventional shift views};

    \node[box, below=0.55cm of screen, minimum width=15.0cm, minimum height=3.2cm, fill=white, dashed] (block) {};
    \node[anchor=north west, font=\footnotesize\bfseries, text=accent] at ([xshift=8pt,yshift=-6pt]block.north west) {$L = 12$ pre-norm transformer blocks (RMSNorm + QK-Norm + SwiGLU)};

    \node[smallbox, fill=softbg, text width=4.0cm, minimum height=1.85cm] (rowattn) at ([xshift=-5.0cm,yshift=-0.30cm]block.center) {\textbf{Sparse row attention}\\[1pt]$O(R \cdot d \cdot (K+G))$\\[1pt]Self + $K$ nbrs + $G$ hubs + $\text{do}$};
    \node[smallbox, fill=softbg, text width=4.5cm, minimum height=1.85cm] (colattn) at ([xshift=0.25cm,yshift=-0.30cm]block.center) {\textbf{ISAB + GQA col.\ attn.}\\[1pt]$O(d \cdot n_{\text{ctx}} \cdot M)$\\[1pt]Unmasked $M=64$ slots\\+ direct query \& twin bias};
    \node[smallbox, fill=softbg, text width=3.3cm, minimum height=1.85cm] (ffn) at ([xshift=5.25cm,yshift=-0.30cm]block.center) {\textbf{SwiGLU FFN}\\[1pt]Channel mixing\\per cell $(r,j)$};

    \draw[arrow] (rowattn) -- (colattn);
    \draw[arrow] (colattn) -- (ffn);

    \node[box, below=0.65cm of block, xshift=-4.0cm, text width=6.5cm, minimum height=2.0cm] (valhead) {\textbf{HL-Gauss distributional head}\\[2pt]128 bins on $[-6, 6]$\\Outputs $\hat{\mu}, \hat{\sigma}, [q_{05}, q_{50}, q_{95}]$\\(Rung 1, Rung 2, Rung 3)};
    \node[box, below=0.65cm of block, xshift=4.0cm, text width=6.5cm, minimum height=2.0cm] (graphhead) {\textbf{Sparse graph head}\\[2pt]Cross-row bilinear moments\\+ $2\times$ sparse triangle blocks\\Outputs $P(i\to j),\ P(i\leftrightarrow j),\ P(i\leadsto j)$};

    \draw[arrow] (input) -- (screen);
    \draw[arrow] (screen) -- (block);
    \draw[arrow] (block.south -| valhead.north) -- (valhead.north);
    \draw[arrow] (block.south -| graphhead.north) -- (graphhead.north);
\end{tikzpicture}%
}
\caption{High-level overview of the ULoC architecture. Two heads form the predictions: a distributional value head for Rungs 1--3 and a sparse head for causal graph discovery.}
\label{fig:arch}
\end{figure}

Given a dataset with $n_{\text{ctx}}$ context rows (which may contain both observational rows and interventional rows from experiments), $n_{\text{qry}}$ query rows (representing the causal question asked), and $d$ variables, let $R = n_{\text{ctx}} + n_{\text{qry}}$ denote the total number of rows. ULoC encodes each cell $(r, j)$ as an $E$-dimensional embedding ($E = 512$), forming a tensor $H \in \mathbb{R}^{R \times d \times E}$ that is refined through $L = 12$ transformer blocks ($48.8\text{M}$ parameters total). To scale beyond small tabular benchmarks to real-world data, ULoC combines multi-view neighbor screening, hub-augmented sparse row attention, multi-layer Induced Set Attention Blocks (ISAB) with Grouped-Query Attention (GQA), and a sparse triangle-reasoning graph head (see Figure~\ref{fig:arch}).

\subsection{Cell Encoding}
Every cell $(r, j)$ in the data is encoded by a 9-dimensional feature vector concatenated with a random unit-norm column identifier $c_j \in \mathbb{R}^{64}$. Sampling fresh identifiers discourages reliance on column order. The feature vector contains the following components:
\begin{enumerate}[leftmargin=1.8em, itemsep=1pt]
    \item $x_{r,j}$: standardised numeric value (zeroed if missing or masked as a target);
    \item $\widehat{F}_j(x_{r,j})$: rank-preserving \emph{empirical cumulative distribution function} (CDF) estimated from 16 quantiles of the context column. This aims to make the model robust to heavy tails and monotone non-linearities;
    \item $\texttt{is\_obs}$, $\texttt{is\_miss}$, $\texttt{is\_do}$, $\texttt{is\_target}$: binary flags indicating whether the cell was (naturally) observed, missing, intervened upon, or masked as the target for prediction;
    \item $\texttt{is\_qry}$: distinguishes query rows from context rows;
    \item $\texttt{mode\_is\_mean}$: alternates between predicting the distribution of an individual's outcome ($Y$) and uncertainty about the \emph{average} outcome ($\mathbb{E}[Y \mid \doop(\cdot)]$). The latter is used for ATE and CATE intervals.
    \item $\log(1 + n_{\text{ctx}})/15$: the context size on a logarithmic scale. This is to inform the network of sample size, for uncertainty calibration.
\end{enumerate}

\subsection{Neighbor Screening}
Before the transformer layers run, ULoC selects a compact set of $K$ candidate neighbors $\mathcal{N}(j) \subset \{1, \dots, d\} \setminus \{j\}$ for each variable $j$ (default $K = 16$ during training, adjustable at inference). This is to avoid quadratic attention costs, and to prevent irrelevant data from diluting the result (based on the assumption that real causal graphs are sparser in nature). Rather than relying on linear methods, screening scores pairs across \emph{four statistical views}:
\begin{enumerate}[leftmargin=1.8em, itemsep=1pt]
    \item \emph{Linear + Woodbury ridge view:} captures direct linear (and partial) correlations;
    \item \emph{Quadratic view} ($z^2 - 1$): captures non-linear dependencies;
    \item \emph{Empirical CDF view:} captures rank/monotone and heavy-tailed dependencies;
    \item \emph{Interventional shift view:} measures how much variable $j$'s mean shifts when variable $i$ is intervened upon ($\texttt{is\_do} = 1$), which can help identify causal descendants.
\end{enumerate}

For a fixed size, forming column summaries takes $O(nd)$ work. Comparing every pair of columns takes $O(d^2)$ work even when only the top $K$ neighbours are retained. Processing blocks of $B$ columns at a time bounds the pairwise score peak memory to $O(Bd)$. In sum, screening takes $O(nd + d^2)$ work.

\subsection{Sparse Row Attention}
Within each row $r$, variable $j$ must be able to communicate with other variables to reason about confounders, parents, and mediators. In ULoC's \texttt{SparseRowAttention}, each variable $j$ attends to:
\begin{itemize}[leftmargin=1.6em, itemsep=1pt]
    \item itself and its $K$ neighbors $\mathcal{N}(j)$;
     \item $G = 8$ learned global \emph{Row-Hub tokens}, summary vectors that aggregate information across all $d$ variables in row $r$, allowing every variable to access global row context without ``full'' attention; and
    \item a pooled \emph{intervention summary token} $\texttt{row\_do}$ averaging all intervened cells in row $r$ using a simple mean.
\end{itemize}

\subsection{Sub-Quadratic Column Attention}
Across rows within each column $j$, standard self-attention costs $O(d \cdot n_{\text{ctx}}^2)$. ULoC replaces this with a multi-layer \emph{Induced Set Attention Block} (ISAB), combined with \emph{Grouped-Query Attention} (GQA):
\begin{itemize}[leftmargin=1.6em, itemsep=1pt]
    \item \textbf{Context mixing ($O(d \cdot n_{\text{ctx}} \cdot M)$):} In each layer, $M = 64$ learned tokens attend over all $n_{\text{ctx}}$ context rows and broadcast back via two unmasked attention calls.
    \item \textbf{Grouped-Query Attention ($H = 8$, $H_{\text{kv}} = 2$):} Reduces context KV-cache memory by \emph{4$\times$}, enabling cached inference over far larger tables.
    \item \textbf{Direct query attention \& KV caching:} Each query row attends only to itself and the context. Reusing the cached keys and values takes $O(n_{\text{ctx}} \cdot n_{\text{qry}})$ per column.
\end{itemize}

\subsection{Prediction Heads}
\paragraph{HL-Gauss distributional value head.}
ULoC maps the target cell's final hidden state to logits over 128 bins spanning $[-6,6]$ on a standardised scale. Training uses Histogram-Loss Gaussian (HL-Gauss) soft targets. The predicted bin probabilities convert into a mean $\hat{\mu}$, a standard deviation $\hat{\sigma}$ and quantiles $[q_{05},q_{50},q_{95}]$ (the latter enabling prediction of medians).

\paragraph{Sparse graph head.}
In order for ULoC to infer causal structure (both direct causal edges and unobserved confounders) alongside outcome predictions, the architecture includes a graph head. From the context representations $H_{\text{ctx}}$, ULoC predicts causal structure strictly over the $(d, K)$ candidate neighbor pairs (thus avoiding $O(d^2)$ memory):
\begin{enumerate}[leftmargin=1.8em, itemsep=1pt]
        \item \textbf{Pair summaries:} For each variable $i$ and candidate neighbor $j \in \mathcal{N}(i)$, ULoC aggregates across
        the context rows to summarise how $i$ and $j$ co-vary and how $j$ shifts when $i$ is intervened upon,
        forming a single pair vector $e_{i,j}$.
        \item \textbf{Triangle reasoning.} Finding shared neighbours takes $O(dK^3)$ comparisons. Two \emph{Sparse Triangle Blocks} then update the pair vectors in $O(dK^2)$ work
        using shared neighbors $k$ (triples $(i, k, j)$), helping distinguish direct causes from common causes ($i \leftarrow k \to j$), indirect chains ($i \to k \to
        j$), and colliders ($i \to k \leftarrow j$).
        \item \textbf{Graph predictions:} Three linear layers map each vector $e_{i,j}$ to probabilities indicating a direct
        edge $P(i \to j)$, an unobserved confounder $P(i \leftrightarrow j)$, and whether $i$ causes $j$ directly or indirectly, $P(i \leadsto j)$.
    \end{enumerate}
To turn these edge probabilities into a DAG, ULoC selects high-expected-F1 links and orients them greedily without creating cycles.

\section{Addressing the Ladder of Causation}
\label{sec:rungs}

A central consideration in ULoC is that \emph{all three rungs and causal discovery share the exact same representation}; only the query row's role flags and an (optional) index (\texttt{twin\_idx}) linking a counterfactual query to its factual row change (see Table~\ref{tab:rungs}).

\begin{table}[t]
\centering
\resizebox{\textwidth}{!}{%
\begin{tabular}{@{}lllll@{}}
\toprule
\textbf{Task / rung} & \textbf{Context rows} & \textbf{Query row flags} & \textbf{\texttt{twin\_idx}} & \textbf{Output} \\
\midrule
Rung 1 (Association) & Obs (and opt.\ Int) & $\texttt{is\_obs}=1$ on $X$, $\texttt{is\_target}=1$ on $Y$ & $-1$ & $P(Y \mid X=x)$ \\
Rung 2 (Intervention) & Obs (and opt.\ Int) & $\texttt{is\_do}=1$ on $T$, $\texttt{is\_target}=1$ on $Y$ & $-1$ & $P(Y \mid \doop(T=t))$ \\
Rung 2 (ATE / CATE) & Obs (and opt.\ Int) & Same + $\texttt{mode\_is\_mean}=1$ & $-1$ & Distribution over $\mathbb{E}[Y \mid \doop(T=t)]$ \\
Data Fusion & Obs ($\texttt{is\_do}=0$) + RCT ($\texttt{is\_do}=1$) & $\texttt{is\_do}=1$ on $T$, $\texttt{mode\_is\_mean}=1$ & $-1$ & Estimated $\mathbb{E}[Y \mid \doop(T=t)]$ \\
Rung 3 (Counterfactual) & Includes unit $i$'s factual $(x_i, t_i, y_i)$ & $\texttt{is\_do}=1$ on $T=t'$, $\texttt{is\_target}=1$ on $Y$ & $r_i$ & $P(Y_i(t') \mid x_i, t_i, y_i)$ \\
Graph Discovery & Obs (and opt.\ Int) & None required & --- & $P(i\to j), P(i\leftrightarrow j), P(i\leadsto j)$ \\
\bottomrule
\end{tabular}%
}
\caption{Unified query interface across Pearl's Ladder of Causation in ULoC.}
\label{tab:rungs}
\end{table}

\subsection{Rung 2: Interventions and Data Fusion}
To estimate an interventional query $P(Y \mid \doop(T = t))$, the query row marks the treatment cell with $\texttt{is\_do} = 1$ and leaves non-conditioned covariates masked (e.g. for ATE estimation).
\begin{itemize}[leftmargin=1.6em, itemsep=2pt]
    \item \textbf{Average effects.} With $\texttt{mode\_is\_mean}=1$, ULoC predicts the mean outcome under each treatment. Their difference estimates the average treatment effect, conditional on any supplied covariates. We approximate 90\% intervals for ATE and CATE by assuming zero covariance between the two estimated means and a normal distribution for their difference.

    \item \textbf{Data fusion.} ULoC can combine observational and randomised trial rows in one context. The treatment cell carries $\texttt{is\_do}=1$ for trial participants and $\texttt{is\_do}=0$ for observational rows. This lets the model distinguish the two sources when estimating an intervention's effect.
\end{itemize}

\subsection{Rung 3: Counterfactuals and Abduction}
\label{sec:rung3}
A unit's observed outcome can reveal information about unobserved factors that also affect its response under a different treatment. Inferring these factors from observations is called \emph{abduction}. ULoC approximates this step implicitly by linking each counterfactual query to the unit's factual record through a \emph{twin-row mechanism}.

\begin{enumerate}[leftmargin=1.8em, itemsep=1pt]
    \item Unit $i$'s complete factual row $(x_i, t_i, y_i)$, including its observed outcome $y_i$, resides in the context at row index $r_i$.
    \item The counterfactual query row specifies the hypothetical intervention $\doop(T = t')$, masks $Y$ as the target, and sets $\texttt{twin\_idx} = r_i$.
    \item Inside every layer's column attention, a learned bias (\texttt{same\_unit\_bias}) adjusts the attention the query gives to row $r_i$ in each column, including the outcome column $Y$.
\end{enumerate}

\paragraph{What the data can identify.}
Individual counterfactuals generally require assumptions beyond what observational and experimental data establish~\cite{bareinboim2022pearl}. For example, a randomised trial can identify the distribution of outcomes under each treatment while leaving open how the same individual would respond to both. This may appear to be a reason not to include counterfactual support in PFNs. However, ULoC includes support on the basis that the range of possible estimates can certainly be constrained by the network, and a point estimate with intervals that depend on assumptions encoded in training priors is nevertheless useful in practical contexts.

\section{Training Prior and Pretraining}
\label{sec:training}

ULoC minimises a joint loss over value predictions and graph structure. The HL-Gauss loss covers all three rungs. For tasks with graph labels, each candidate pair $(i,j)$ with $j \in \mathcal{N}(i)$ contributes a three-class cross-entropy loss for edge direction ($i \to j$, $j \to i$, or no edge) and separate binary cross-entropy losses for latent confounding and ancestry (a directed path from $i$ to $j$). Real RCT tasks contribute only to the value loss.

\[
    \mathcal{L} = \mathcal{L}_{\text{HL-Gauss}}(\text{Rung 1, 2, 3}) + \lambda_g \Big(\mathcal{L}_{\text{edge}} + \mathcal{L}_{\text{conf}} + \lambda_a \mathcal{L}_{\text{anc}}\Big).
\]
Training batches are sampled from a mixture of synthetic and real-world data:
\begin{itemize}[leftmargin=1.6em, itemsep=2pt]
    \item \textbf{Synthetic SCMs ($d \in [2, 1024]$, $n \in [48, 4096]$):} Random DAGs with diverse mechanisms, heavy-tailed noise, latent confounders, and instrumental-variable structures.
    \item \textbf{Real-world tabular ($p_{\text{real}} = 0.30$):} Over $1{,}200$ real tabular datasets (OpenML, UCI, Hugging Face, scientific datasets) providing realistic mixed features and empirical data distributions.
    \item \textbf{Real experimental templates ($p_{\text{rct}} = 0.12$):} Randomised controlled trial data that aims to teach the model to exploit $\texttt{is\_do} = 1$ rows for fusing observational and interventional data.
\end{itemize}
The real-data sampling probabilities apply to tables with $d \leq 512$. Wider tables use synthetic SCMs exclusively. We train with \texttt{AdamW}, cosine learning-rate decay and exponential moving average (EMA) weights.

\section{Empirical Evaluation}
\label{sec:benchmarks}

ULoC has been evaluated on a variety of different benchmarks. Notably, none of the datasets in benchmarks have been used for training. Results, therefore, are in this sense zero-shot.

Unless otherwise specified, predictions are averaged over four random column-ID assignments ($n_{\text{ens}}=4$). Scaling measurements use a single pass ($n_{\text{ens}}=1$).

\subsection{Data fusion on LaLonde}
We used the \href{https://www.nber.org/~rdehejia/data/}{Dehejia--Wahba sample of the LaLonde job training data}. In each of five splits, we combined 100 treated National Supported Work (NSW) participants with 200 controls from the Panel Study of Income Dynamics. We estimated the average treatment effect on 1978 earnings for those same 100 treated participants (ATT) as we added nested samples of NSW trial rows, half from each arm.

\begin{table}[htbp]
\centering
\small
\begin{tabular}{@{}lrrrr@{}}
\toprule
Additional trial rows & 0 & 20 & 40 & 80 \\
\midrule
ULoC & 1,572 & 1,325 & 1,000 & 1,387 \\
Trial difference in means & --- & 2,927 & 1,776 & 1,397 \\
\bottomrule
\end{tabular}
\caption{Mean absolute deviation in US dollars from the earnings difference between the two arms of a disjoint NSW sample, averaged over five splits. The trial-only estimator uses just the additional rows.}
\label{tab:lalonde}
\end{table}

\noindent ULoC came closest to the held-out trial estimate with 40 additional rows (Table~\ref{tab:lalonde}). With 80 rows the two methods differed by only \$10 in mean absolute deviation. Though more varied fusion experiments are needed, this experiment indicates that ULoC can indeed learn to use observational and experimental data to sharpen estimates.

\subsection{Outcome and structure benchmarks}
We evaluated ULoC on Amazon Sales ($N=365$) and Law School Admissions ($N=2{,}000$). We reproduced the first five \href{https://github.com/jr2021/Do-PFN/blob/main/datasets/__init__.py}{Do-PFN regression splits} using shuffled five-fold cross-validation with seed 1. Each row contributes once to the mean squared error (MSE), scaled by the outcome variance in its training fold. For graph discovery we used the first 1,000 observational rows or the full dataset if smaller.

Table~\ref{tab:cfm_bench} gives published TabPFN-CFM results for context. We could not verify that Zhu et al.~\cite{zhu2026tabpfncfm} used the same folds, and therefore are not comfortable suggesting results can be compared against it. We report interventions with the treatment alone and with factual covariates $X$ separately as $X$ can include descendants of treatment. For counterfactuals (CF), ULoC links each query to its factual row in a batch of up to 64 factual test rows added to the training context. Zhu et al.\ describe supplying intervened covariates and the factual outcome. Again, this consideration prevents direct comparison.

We evaluate all rows, including those where the assigned treatment is identical to the observed treatment (197 of 365 Amazon rows and 1,018 of 2,000 Law School rows). In these cases, the correct counterfactual prediction is simply the observed outcome, which is already available to ULoC. The reported counterfactual errors therefore include both changed and unchanged treatments.

\begin{table}[htbp]
\centering
\small
\textbf{Amazon Sales and Law School Admissions}\par\smallskip
\resizebox{\textwidth}{!}{%
\begin{tabular}{@{}llrrrrr@{}}
\toprule
Dataset & Model & \multicolumn{4}{c}{Outcome MSE ($\downarrow$)} & Adj.\ AUROC \\
\cmidrule(lr){3-6}
& & Obs. & $\doop(T)$ alone & $\doop(T)$ with $X$ & CF & ($\uparrow$) \\
\midrule
Amazon Sales & ULoC & 0.040 & 1.773 & 8.562 & 2.232 & 0.640 \\
& TabPFN-CFM & 0.013 & --- & 0.455 & 0.505 & 0.708 \\
\midrule
Law School & ULoC & 0.879 & 0.947 & 0.963 & 0.032 & 0.971 \\
& TabPFN-CFM & 0.873 & --- & 0.904 & 0.124 & 0.886 \\
\bottomrule
\end{tabular}%
}
\caption{Outcome and structure estimates without graph input. Published TabPFN-CFM values come from Zhu et al.~\cite{zhu2026tabpfncfm}, Tables 4--7. The dash indicates no published treatment-only estimate.}
\label{tab:cfm_bench}
\end{table}

\noindent On Amazon Sales, supplying factual covariates increased ULoC's intervention MSE from 1.773 to 8.562. On Law School the corresponding change was small (0.947 to 0.963). At a threshold of 0.5, directed adjacency accuracy was 77\% on Amazon Sales and 67\% on Law School despite the high Law School AUROC. We speculate that intervention MSE in this particular experiment suffers because several factual covariates are downstream of the treatment and would themselves change under the intervention.

\subsection{Synthetic structural causal models}
\paragraph{Random Fourier features.}
We generated 50 graphs with 6 to 24 observed variables and random Fourier feature (RFF) mechanisms. For each graph we also generated a version with a hidden common cause of treatment and outcome. Within each version we kept the graph, mechanisms and 16 test units fixed as we increased the number of context rows.

We flipped each unit's binary treatment and simulated its outcome using the same exogenous noise. We scored both intervention and counterfactual predictions against this outcome. The intervention query supplied the other factual covariates, which can include descendants of treatment. The counterfactual query linked to the full factual row. We divided squared errors by the outcome variance in the context, to make results comparable across SCMs of different scales.

\begin{table}[htbp]
\centering
\small
\begin{tabular}{@{}lrrrrrr@{}}
\toprule
& & \multicolumn{3}{c}{Outcome MSE ($\downarrow$)} & \multicolumn{2}{c}{AUROC ($\uparrow$)} \\
\cmidrule(lr){3-5}\cmidrule(lr){6-7}
Model and setting & Rows & Obs. & Int. & CF & Adj. & Conf. \\
\midrule
ULoC, fully observed & 32 & 1.054 & 1.222 & 0.861 & 0.804 & --- \\
 & 256 & 0.865 & 1.059 & 0.744 & 0.947 & --- \\
 & 1,024 & 0.834 & 1.035 & 0.727 & 0.969 & --- \\
\midrule
ULoC, confounded & 32 & 1.053 & 1.154 & 0.771 & 0.794 & 0.569 \\
 & 256 & 0.952 & 1.079 & 0.734 & 0.943 & 0.633 \\
 & 1,024 & 0.916 & 1.042 & 0.716 & 0.968 & 0.652 \\
\midrule
\multicolumn{7}{@{}l}{\emph{Published TabPFN-CFM results on separate graphs}} \\
TabPFN-CFM & 32 & 0.803 & 1.010 & 0.809 & 0.716 & 0.757 \\
& 256 & 0.600 & 0.802 & 0.654 & 0.837 & 0.807 \\
& 1,024 & 0.537 & 0.765 & 0.607 & 0.889 & 0.828 \\
\bottomrule
\end{tabular}
\caption{RFF results by context size. ULoC scores average 50 graphs per setting. Confounding AUROC is undefined without positive pairs. Zhu et al.~\cite{zhu2026tabpfncfm} (Tables 16--17) used different graphs, so comparisons across sample sizes apply only within each setting, not cross-setting.}
\label{tab:rff}
\end{table}

\noindent With 1,024 rows, adjacency AUROC reached 0.969 on fully observed graphs and 0.968 on confounded graphs (Table~\ref{tab:rff}). Identifying shared hidden causes remained harder. Confounding AUROC increased from 0.569 with 32 rows to 0.652 with 1,024 rows (95\% bootstrap intervals of 0.492--0.645 and 0.588--0.719, respectively). Results suggest that ULoC's ability to recover graph structure is relatively robust to hidden confounding, even though the ability to detect confounders remains a challenge.

\paragraph{Linear instrumental variable example.}
In order to evaluate how unobserved confounding affects predictions across all three rungs, we generated 1,024 rows from a model with a binary treatment, an instrument and a common cause of treatment and outcome. For one fixed treated unit, we compared predictions with analytical targets for the observed treatment and for switching treatment off. With the common cause observed, absolute errors were 0.030 for the observational mean, 0.344 for the mean under intervention and 0.217 for the individual counterfactual. Hiding the common cause changed the errors to 0.071, 0.234 and 0.240, respectively. With the common cause hidden, ULoC assigned a probability of 0.087 to confounding between treatment and outcome.

\subsection{CausalArena Discovery Suite}
CausalArena~\cite{li2026causalarena} evaluates causal discovery on unconfounded SCMs from three families. Each family has an observational regime (\texttt{Obs}) and a mixed observational--interventional regime (\texttt{Obs+Int}). For Table~\ref{tab:causalarena}, we benchmarked ULoC against all 6,000 public tables (600 SCMs, single pass $n_{\text{ens}} = 1$, up to 1,000 rows per table). CausalArena has a held-out set of 600 SCMs, and we aim to submit ULoC to the leaderboard for third-party verification in the near future.

The split-macro row below gives equal weight to each split, mirroring the benchmark's own scoring mechanism; we also report the table-weighted average across all 6,000 tables.

\begin{table}[h]
\centering
\small
\begin{tabular}{@{}lcccc@{}}
\toprule
\textbf{Split (Obs / Obs+Int)} & \textbf{F1 @0.50} $\uparrow$ & \textbf{F1 @0.25} $\uparrow$ & \textbf{Bayes-F1} $\uparrow$ & \textbf{AUROC} $\uparrow$ \\
\midrule
Synthetic ($2{,}500$ each) & $0.586$ / $0.577$ & $0.620$ / $0.606$ & $0.612$ / $0.601$ & $0.844$ / $0.837$ \\
Semantic ($250$ each)      & $0.437$ / $0.460$ & $0.509$ / $0.533$ & $0.498$ / $0.520$ & $0.818$ / $0.822$ \\
Formula ($250$ each)       & $0.403$ / $0.473$ & $0.482$ / $0.519$ & $0.466$ / $0.506$ & $0.815$ / $0.824$ \\
\midrule
\textbf{Split macro (6 splits)} & $0.489$ & $0.545$ & $0.534$ & $0.827$ \\
\textbf{Table-weighted (6,000 tables)} & $0.559$ & $0.596$ & $0.588$ & $0.837$ \\
\bottomrule
\end{tabular}
\caption{Zero-shot causal discovery on all 6,000 public CausalArena tables across synthetic, semantic, and formula-grounded SCMs ($n_{\text{ens}} = 1$, $n \leq 1{,}000$).}
\label{tab:causalarena}
\end{table}

\noindent Across all 6,000 public tables, split-macro F1 was $0.545$ at a threshold of $0.25$, $0.534$ with Bayes-F1 decoding, and $0.489$ at a threshold of $0.50$, with a split-macro AUROC of $0.827$ (table-weighted: $0.596$ at $0.25$, $0.588$ Bayes-F1, $0.559$ at $0.50$ with precision $0.82$ and recall $0.44$, and AUROC $0.837$). With interventional rows, Bayes-F1 and AUROC improved on semantic and formula-grounded SCMs and decreased slightly on synthetic SCMs. In sum, single-pass discovery performance is encouraging on the full public CausalArena suite, and as of the time of writing, would warrant a public-data side F1-based rank of 4 on the leaderboard of 20 algorithms.

\subsection{Scaling Benchmarks}

To check scaling, we time screening, context encoding with graph prediction, and decoding 16 queries from an FP16 key--value cache on Apple Silicon. Inputs are synthetic tensors already on the device. Each configuration has one timed pass after a common warm-up. MPS reports the memory occupied by live tensors after decoding, including the model and cache. Temporary allocations during inference can exceed this snapshot. Per-cell values use $n_{\text{ctx}}d$ as the denominator.

\begin{table}[h]
\centering
\resizebox{\textwidth}{!}{%
\begin{tabular}{@{}lccccc@{}}
\toprule
\textbf{Regime} & \textbf{Dimensions $(d, n)$} & \textbf{Cells} & \textbf{Latency (ms)} & \textbf{$\mu$s / cell} & \textbf{KiB / cell} \\
\midrule
Wide ($d=256$)   & $d=256,\ n=128$      & $32{,}768$      & $978.6$      & $29.9$ & $11.90$ \\
Wide ($d=1000$)  & $d=1{,}000,\ n=128$  & $128{,}000$     & $7{,}571.0$  & $59.1$ & $7.59$ \\
Wide ($d=5000$)  & $d=5{,}000,\ n=128$  & $640{,}000$     & $37{,}700.8$ & $58.9$ & $6.49$ \\
\midrule
Tall ($n=4096$)  & $d=16,\ n=4{,}096$   & $65{,}536$      & $1{,}927.6$  & $29.4$ & $8.96$ \\
Tall ($n=16384$) & $d=16,\ n=16{,}384$  & $262{,}144$     & $7{,}425.9$  & $28.3$ & $6.76$ \\
Tall ($n=65536$) & $d=16,\ n=65{,}536$  & $1{,}048{,}576$ & $28{,}931.6$ & $27.6$ & $6.21$ \\
\bottomrule
\end{tabular}%
}
\caption{Measured ULoC inference latency and post-query MPS tensor allocation per context cell on a single Apple Silicon laptop.}
\label{tab:scaling}
\end{table}

At $n=128$, increasing $d$ from 1,000 to 5,000 increased latency by $5.0\times$. At $d=16$, increasing $n$ from 4,096 to 65,536 increased latency by $15.0\times$. Pairwise screening may dominate at larger widths. These results suggest that inference latency scales approximately linearly with the number of input cells, as expected. However, this holds only across the tested dimensions; additional experiments are needed outside the range.

\section{Discussion, Limitations, and Future Work}
\label{sec:limitations}

This paper presented ULoC, an open-weight, full-rung causal PFN. Initial benchmarks show encouraging potential, and we hope to improve model performance in the future. In particular, we have identified the following limitations as fertile ground for future work:

\begin{enumerate}[leftmargin=1.8em, itemsep=3pt]
    \item \textbf{Uncertainty and identification.} ULoC's intervals describe uncertainty under its training prior. When several causal explanations fit the data, the range of effects compatible with those data can be wider. Reporting that range under explicit assumptions would help users assess how much the prior influences a prediction.
    \item \textbf{Prior-fit and out-of-distribution detection:} ULoC currently returns an interval without warning when given data outside its training prior. Again, via in-network learning or external checks, this could be addressed to warn users when their dataset looks unfamiliar and when predictions should be treated with caution.
    \item \textbf{Panel data and cyclic systems:} ULoC currently assumes i.i.d. rows and acyclic causal graphs. Supporting longitudinal panels and adding cyclic equilibrium SCMs would extend the number of real-world use cases it can support.
    \item \textbf{Data fusion.} On LaLonde, adding trial rows reduced the average discrepancy from the held-out estimate, but the improvement varied with trial size. Independent trials with different populations would help establish how well this result generalises.
\end{enumerate}

\section*{Acknowledgements}
The author wishes to acknowledge the pioneering work behind TabPFN~\cite{hollmann2025tabpfn}, CausalPFN~\cite{balazadeh2025causalpfn}, and TabPFN-CFM~\cite{zhu2026tabpfncfm} in devising and popularising prior-data fitted networks for tabular and causal inference.

\end{document}